\documentclass[letterpaper]{article} % DO NOT CHANGE THIS
\usepackage{aaai2027}
\usepackage[hyphens]{url}  % DO NOT CHANGE THIS
\usepackage{graphicx} % DO NOT CHANGE THIS
\usepackage{natbib}  % DO NOT CHANGE THIS AND DO NOT ADD ANY OPTIONS TO IT
\usepackage{caption} % DO NOT CHANGE THIS AND DO NOT ADD ANY OPTIONS TO IT
\usepackage{algorithm}
\usepackage{algorithmic}

\usepackage{newfloat}
\usepackage{listings}
\DeclareCaptionStyle{ruled}{labelfont=normalfont,labelsep=colon,strut=off} % DO NOT CHANGE THIS
\floatstyle{ruled}
\newfloat{listing}{tb}{lst}{}
\floatname{listing}{Listing}

\usepackage{booktabs}

\usepackage{amsmath} 
\usepackage{amsfonts}
\usepackage{multirow}
\usepackage[table]{xcolor} 
\usepackage{amssymb}
\usepackage{bbding}
\usepackage{algorithm}
\usepackage{subcaption}
\usepackage{array}
\usepackage{pifont}

\title{FlexNM: Adaptive Sparse Planes for Semi-structured LLM Compression}
\author{
     \textbf{Meng Li\textsuperscript{1,2}},
     \textbf{Peisong Wang\textsuperscript{2}},
     \textbf{Hongli Wen\textsuperscript{2}},
     \textbf{Qinghao Hu\textsuperscript{2}},\\
     \textbf{Zhihui Wei\textsuperscript{1}},
     \textbf{Jian Cheng \textsuperscript{2\rm{*}}}
}
\affiliations{
    \textsuperscript{1}Nanjing University of Science and Technology,
     \textsuperscript{2}Institute of Automation, Chinese Academy of Sciences\\

      \{limeng2024, gswei\}@njust.edu.cn, 
   \{peisong.wang, jcheng\}@nlpr.ia.ac.cn, 
    \{wenhongli2025, huqinghao2014\}@ia.ac.cn,
}

\begin{document}

\maketitle

\begin{abstract}
Large language models incur substantial storage and computational costs. Semi-structured $N\!:\!M$ sparsity offers an effective trade-off between compression and efficient execution, yet most existing training-free $N\!:\!M$ methods optimize weight selection only within local groups under predefined sparsity patterns. This local formulation overlooks model-wide capacity heterogeneity and the potential importance of weights pruned by local masks.
We propose FlexNM, a training-free complementary dual-plane framework for global $N\!:\!M$ sparse-capacity allocation. Given an initial pruning mask, FlexNM decomposes each dense functional unit into two complementary $N\!:\!M$ sparse planes. Using the second moments of structural gradients computed on a small calibration set, it estimates the importance of the base plane and the conditional importance of its complementary plane. FlexNM then globally allocates complete sparse planes under a resource constraint, enabling flexible model-level sparsity through non-uniform allocation while preserving regular local $N\!:\!M$ patterns.
FlexNM is responsible only for global capacity allocation, while the base pruner performs its original local mask selection and weight processing under the resulting configuration. Experiments on LLaMA-2, LLaMA-3, and Qwen models show that FlexNM consistently improves representative $N\!:\!M$ base pruners and provides additional gains when combined with distribution-transformation methods. It further achieves a favorable accuracy--sparsity trade-off compared with existing adaptive sparsity approaches under the evaluated settings.

\end{abstract}

\begin{figure*}[tb]
    \centering
    % =========================
    % Left: Figure (a)
    % =========================
    \begin{minipage}[t]{0.32\textwidth}    
        \centering
        \includegraphics[width=\linewidth]{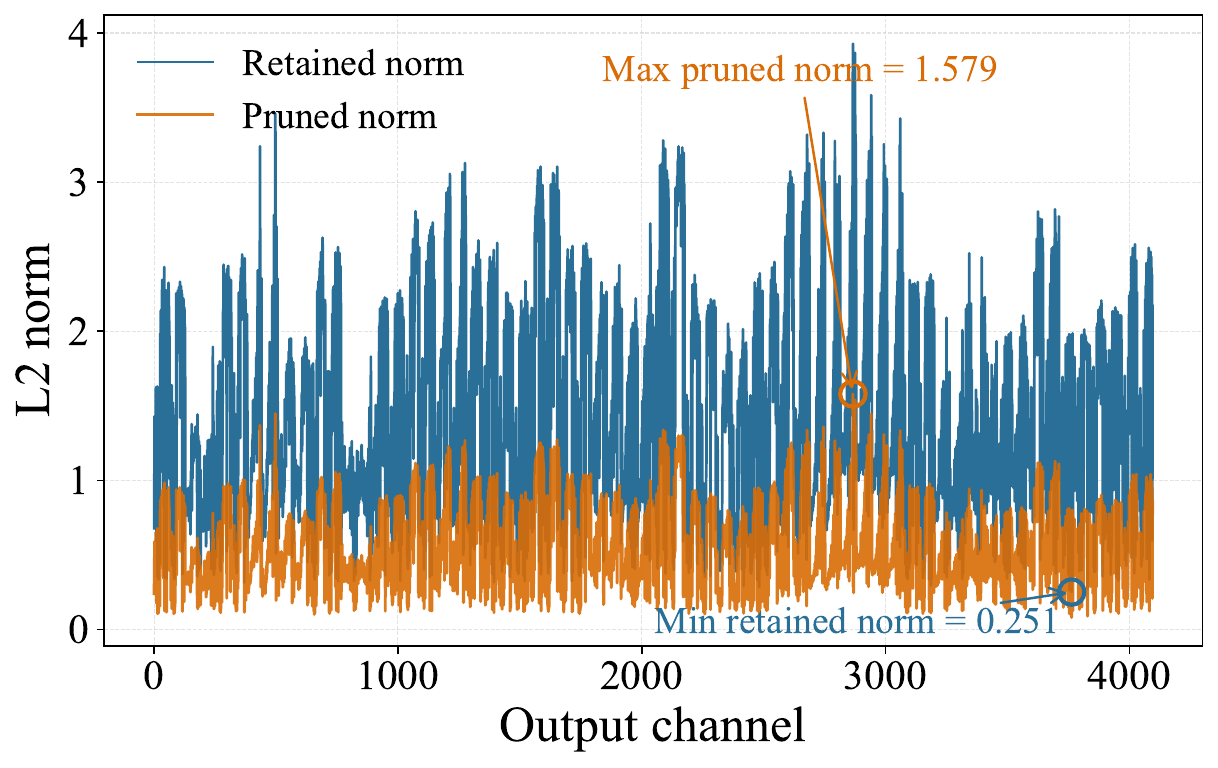}
        \subcaption{}
    \end{minipage}%
    \hfill
    % =========================
    % Middle: Figure (b)
    % =========================
    \begin{minipage}[t]{0.32\textwidth}    
        \centering
        \includegraphics[width=\linewidth]{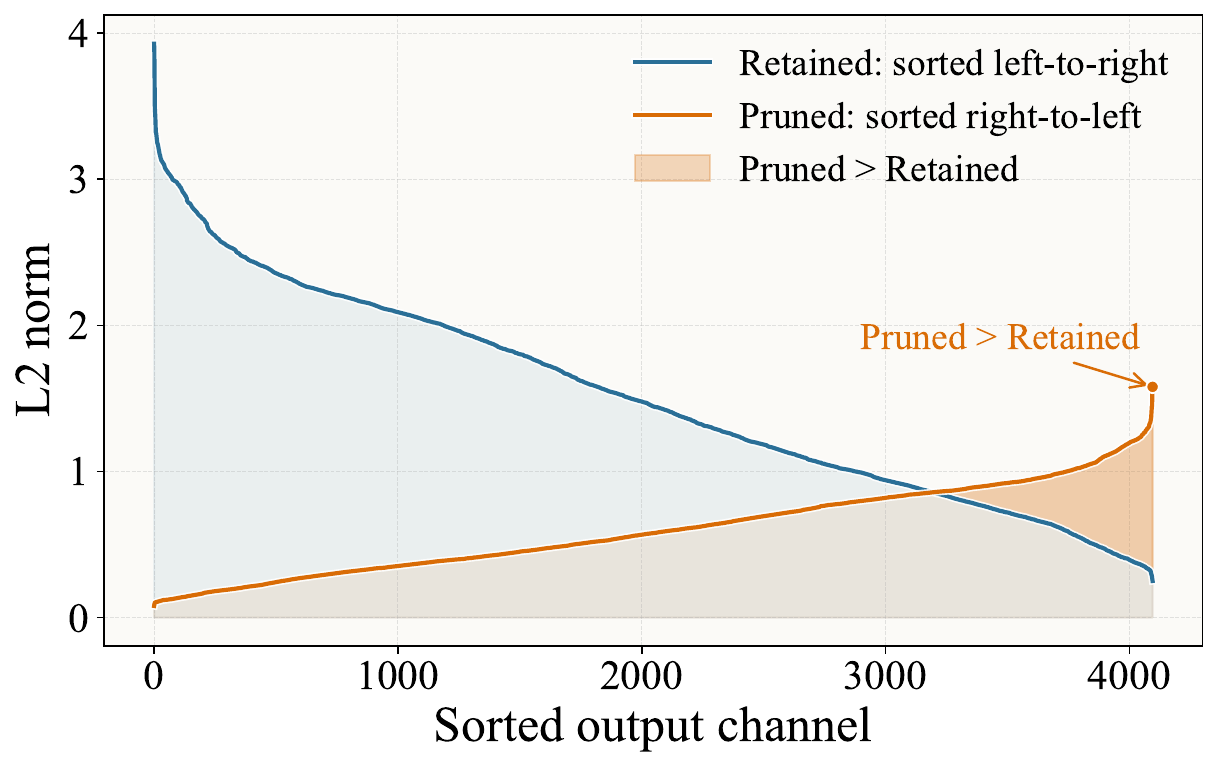}
        \subcaption{}
    \end{minipage}%
    \hfill
    % =========================
    % Right: Figure (c)
    % =========================
    \begin{minipage}[t]{0.32\textwidth}    
        \centering
        \includegraphics[width=\linewidth]{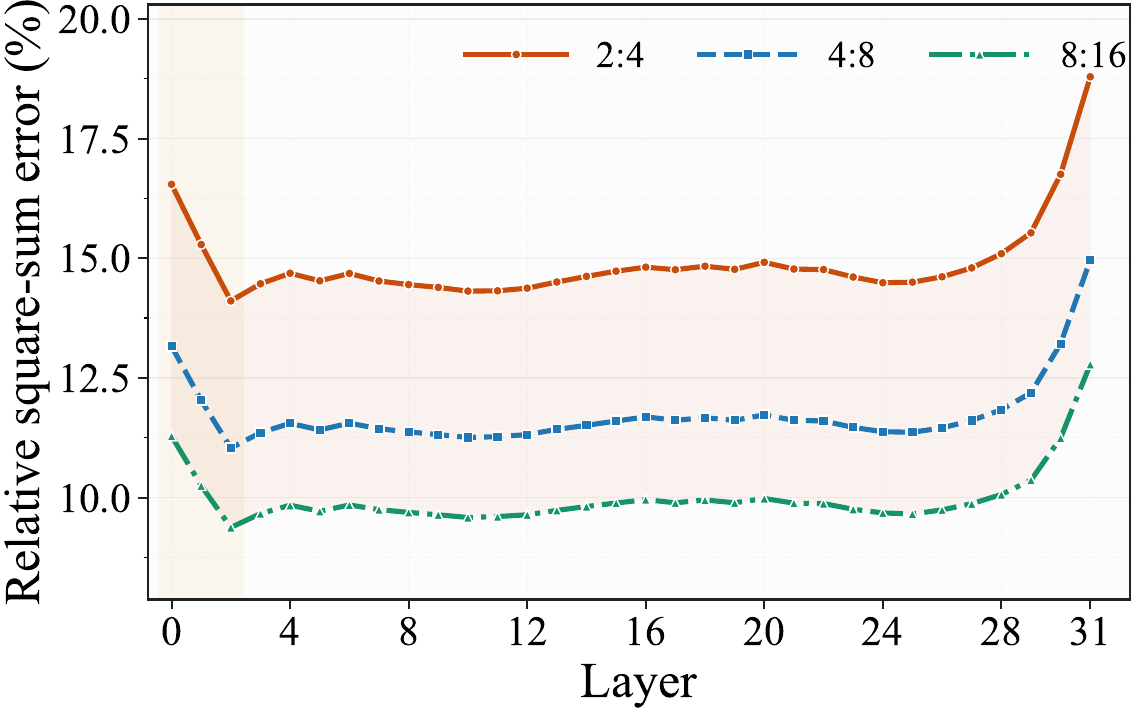}
        \subcaption{}
    \end{minipage}
   
    \caption{
    (a) Distribution of the $\ell_2$ norms of the retained and pruned weights across the output channels of the \textit{k\_proj} module in Layer 2 of LLaMA-2-7B; (b) comparison of the retained and pruned weights after sorting the output channels by their norms, where the orange shaded region on the right denotes channels whose pruned-weight norms exceed the retained-weight norms; and (c) layer-wise relative squared errors under different $N\!:\!M$ sparsity configurations.
    }
    \label{fig_motivation}
    
\end{figure*}


\section{Introduction}
Large language models (LLMs)
\cite{abdin2024phi3,dubey2024llama3,touvron2023llama2,yang2025qwen3technicalreport}
have achieved strong performance across language understanding, generation, reasoning, and code-related tasks. However, their growing parameter counts and computational demands make efficient deployment increasingly challenging. Reducing model storage and inference cost while preserving performance has therefore become a central problem in LLM compression.

Weight pruning reduces deployment cost by removing redundant parameters. Although unstructured pruning provides flexible sparsity, its irregular patterns are difficult to accelerate efficiently.
Semi-structured $N\!:\!M$ sparsity instead retains only $N$ weights within every group of $M$ consecutive weights, offering a practical balance among accuracy, regularity, and execution efficiency \cite{Wanda2024a,frantar2023SparseGPT}. In particular, $2\!:\!4$ sparsity is supported by modern sparse accelerators and has become a promising structure for efficient LLM inference.

Most existing $N\!:\!M$ methods optimize which weights should be retained within each local group according to weight magnitude, activation statistics, or reconstruction error \cite{bai2024sparsellm,gu2026denoiserotator,fang2024maskllm}.
However, local rankings do not necessarily reflect model-wide task importance: weights pruned in one structural unit may be more valuable than weights retained in another. Moreover, due to the structural constraints imposed by $N\!:\!M$ sparsity, existing methods typically adopt a fixed sparsity configuration across different layers, channels, and attention heads, implicitly assuming that all structural units have similar capacity requirements. Large language models, however, exhibit substantial structural heterogeneity, and different units contribute unequally to task outputs. Consequently, local mask optimization alone cannot determine how sparse capacity should be distributed across the model under a global resource budget.
These limitations raise two questions:\textbf{ (1) how can the retained and pruned capacity of local $N\!:\!M$ masks be evaluated under a unified, training-free criterion, and (2) how can this capacity be allocated non-uniformly while preserving regular local $N\!:\!M$ patterns?}

To address these questions, we propose FlexNM, a dual-plane complementary framework for global $N\!:\!M$ sparse-capacity allocation. Given an initial mask produced by a base pruner, FlexNM decomposes each dense functional unit into two complementary $N\!:\!M$ sparse planes. The base plane contains the weights retained by the initial mask, whereas the complementary plane contains the locally discarded weights. For balanced patterns such as $2\!:\!4$, both planes satisfy the same $N\!:\!M$ constraint and together exactly
recover the original dense weights.
FlexNM evaluates the base and complementary sparse planes under a unified loss-based criterion using structural-gradient statistics derived from the end-to-end language-modeling loss on a small calibration set. This yields globally comparable estimates of base-plane importance and conditional complementary-plane importance.
Based on these scores, FlexNM globally allocates complete $N\!:\!M$ sparse planes across MLP units and attention heads under a resource constraint. By adaptively distributing sparse capacity across fine-grained functional units, FlexNM enables flexible model-level sparsity while preserving regular local $N\!:\!M$ patterns.
In addition, FlexNM is responsible only for global sparse-capacity allocation, whereas the base pruner performs its original local mask selection and weight processing under the resulting configuration. This separation allows FlexNM to be readily combined with different $N\!:\!M$ pruning methods.

Our main contributions are summarized as follows:
\begin{itemize}
    \item We introduce a complementary dual-plane representation that jointly evaluates the weights retained and pruned by local $N\!:\!M$ masks. Structural-gradient statistics are used to estimate
    the importance of the base plane and the conditional importance of its complementary plane without additional training.

    \item We formulate $N\!:\!M$ pruning as global sparse-capacity allocation over MLP units and attention heads, enabling flexible model-level sparsity while preserving regular local $N\!:\!M$
    patterns.

    \item Experiments across LLaMA-2, LLaMA-3, and Qwen models show that FlexNM improves representative base pruners, and can be readily integrated with more advanced pruning frameworks such as distribution-transformation methods to provide further gains.

\end{itemize}

% 确保在导言区加载了 subcaption 宏包
% \usepackage{subcaption}

\section{Related work}
\subsection{Semi-structured Pruning}
Semi-structured $N\!:\!M$ sparsity retains $N$ nonzero weights in
every group of $M$ consecutive weights, balancing accuracy,
compression, and hardware efficiency. Existing methods mainly improve
local mask selection or weight reconstruction. SparseGPT
\cite{frantar2023SparseGPT} uses second-order information and error
compensation, while Wanda, Plug-and-Play, and Prune-Zero
\cite{Wanda2024a,zhang2024plugandplay,dong2024prunerzero} develop
importance metrics based on activations, sensitivity, or automated
search. SparseLLM and LLM-Surgeon
\cite{bai2024sparsellm,llmsurgeon2024the} further incorporate
cross-layer curvature information. Other methods improve weight
prunability through rotations or permutations
\cite{gu2026denoiserotator,zou2026permllm}, or learn local sparse masks
through training \cite{fang2024maskllm,liu2025proxsparse}. Despite
these advances, most methods optimize weights within predefined local
patterns and do not explicitly allocate $N\!:\!M$ capacity according
to model-wide importance.

\subsection{Adaptive Sparse-Plane Allocation}
Adaptive sparsity methods distribute pruning budgets across layers,
modules, or structural units according to their importance
\cite{an2024flap,gao2024disp}. Structured pruning approaches estimate
layer-wise or unit-wise sensitivity using outlier statistics,
learnable masks, structural gradients, or iterative search
\cite{yang2023gradient,xu2024besa,wei2024sobp,li2026tyr}. However,
their allocation granularity is typically based on dense structural
units rather than fine-grained $N\!:\!M$ representations.
For $N\!:\!M$ sparsity, SpenseGPT \cite{SpenseGPT} heuristically assigns dense capacity across layers without importance-aware non-uniform allocation, while PATCH \cite{patch} learns block-wise assignments between dense and $N\!:\!M$ patterns through additional training and achieves limited acceleration. Both methods are further restricted to model-level sparsity below $50\%$. In contrast, FlexNM performs training-free global allocation over complete complementary $N\!:\!M$ sparse planes, enabling more flexible sparsity while preserving regular local patterns.

\begin{figure*}[t]
\centering
\includegraphics[width=0.98\textwidth]{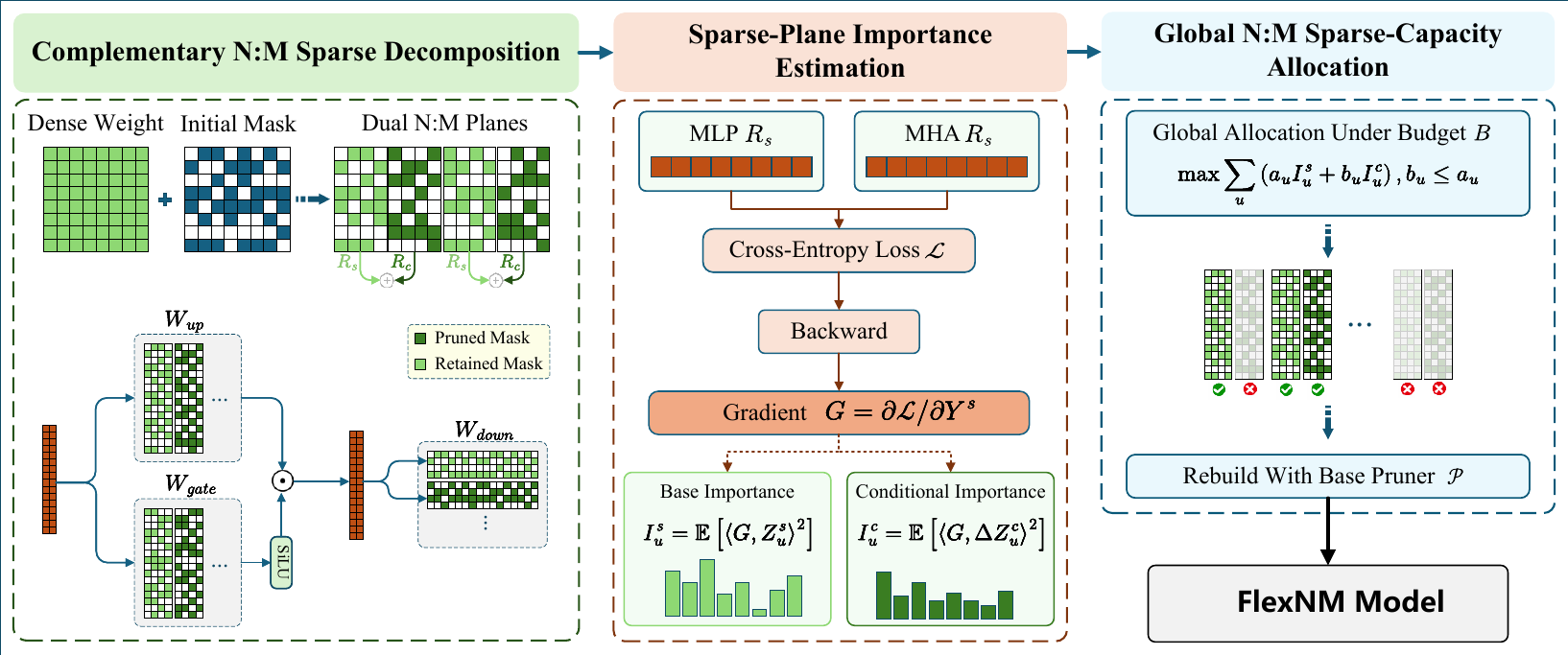} % Reduce the figure size so that it is slightly narrower than the column. Don't use precise values for figure width.This setup will avoid overfull boxes.
\caption{The framework of our method FlexNM. FlexNM reformulates $N\!:\!M$ pruning as global capacity allocation by assigning complementary sparse planes according to their importance.}
\label{fig_framwork}
\end{figure*}

\section{Method}
\subsection{Motivation}
Existing $N\!:\!M$ pruning methods primarily select retained weights
within local groups; however, local optimality does not necessarily
translate into global optimality. As shown in Figure~\ref{fig_motivation} (a)--(b), for a non-negligible proportion of output channels, the aggregate norm of the pruned weights exceeds that of the retained weights in other channels, indicating that weights removed by local masks may still carry substantial information. Figure~\ref{fig_motivation} (c) further reports the layer-wise relative reconstruction errors under different $N\!:\!M$ configurations. Under $2\!:\!4$ sparsity, the relative error exceeds $20\%$ in some layers. More importantly, the errors vary markedly across layers, and similar layer-wise trends are observed under multiple sparsity configurations. This consistency suggests that different layers exhibit inherently different sensitivities to $N\!:\!M$ sparsification.
 It is therefore insufficient to determine only which weights should be retained within each local group. To this end, FlexNM introduces a global capacity-allocation mechanism across layers on top of a base pruner. Its core idea is to represent each dense unit as two complementary $N\!:\!M$ sparse planes and evaluate the task value of the base sparse representation together with its complementary capacity. In this way, FlexNM reformulates $N\!:\!M$ pruning as a global sparse-capacity allocation problem, explicitly modeling both the weights retained by the base mask and their pruned complements, and adaptively allocating sparse capacity across layers according to their global task importance. The framework of our FlexNM is shown in Figure \ref{fig_framwork}. The pseudocode for FlexNM is provided in Appendix A.

\subsection{Problem Formulation}

Given a pretrained model $f_{\Theta}$, calibration data $\mathcal{D}$,
and a base $N\!:\!M$ pruner $\mathcal{P}$, the initial mask for each
weight matrix $W$ is
\begin{equation}
    \mathbf{m}=\mathcal{P}(W,\mathcal{D}),
\end{equation}
subject to the local $N\!:\!M$ constraint.

Let $\mathcal{U}=\mathcal{U}_{\mathrm{MLP}}\cup\mathcal{U}_{\mathrm{Attn}}$
denote the set of MLP intermediate units and attention heads. For each $u\in\mathcal{U}$, $q_u\in\mathcal{Q}_u$ specifies a candidate sparse-capacity configuration, with utility $V_u(q_u)$ and cost $C_u(q_u)$. Under budget $B$, FlexNM solves
\begin{equation}
\begin{aligned}
    \max_{\{q_u\}} \quad &
    \sum_{u\in\mathcal{U}} V_u(q_u) \\
    \mathrm{s.t.}\quad &
    \sum_{u\in\mathcal{U}} C_u(q_u)\le B,
    \qquad q_u\in\mathcal{Q}_u,\ \forall u\in\mathcal{U}.
\end{aligned}
\end{equation}
This formulation globally determines the sparse capacity assigned to each functional unit.

\subsection{Complementary $N\!:\!M$ Sparse Decomposition}

Given the binary mask $\mathbf{m}$ produced by the base pruner, we define its complement as
\begin{equation}
    \overline{\mathbf{m}}=\mathbf{1}-\mathbf{m},
    \qquad
    W^{s}=W\odot\mathbf{m},
    \qquad
    W^{c}=W\odot\overline{\mathbf{m}},
\end{equation}
where $\odot$ denotes element-wise multiplication. The two sparse planes satisfy
\begin{equation}
    W=W^{s}+W^{c},
    \qquad
    \mathbf{m}\odot\overline{\mathbf{m}}=\mathbf{0}.
\end{equation}

We focus on balanced patterns with $N=M/2$, such as $2\!:\!4$, for which both $\mathbf{m}$ and $\overline{\mathbf{m}}$ satisfy the same$N\!:\!M$ constraint. Thus, a dense mapping is exactly decomposed into a base sparse plane $W^{s}$ and a complementary plane $W^{c}$, containing the weights retained and pruned by the initial mask, respectively. This representation enables both parts to be evaluated under the same sparse structure.

FlexNM allocates capacity over complete functional units. For MLPs, the associated projections share one allocation decision, with every $M$ adjacent channels forming an allocation unit. For attention, each head forms an allocation unit and its associated projections follow a consistent allocation.

\subsection{Sparse-Plane Importance Estimation}
\subsubsection{Structural Control Variables.}

FlexNM uses the base $N\!:\!M$ sparse model as the reference state. For each functional unit $u$, we introduce binary variables
$a_u,b_u\in\{0,1\}$, where $a_u$ controls the base sparse plane and $b_u$ controls its complementary plane. The reference configuration is $a_u=1$ and $b_u=0$.

Let $Z_u^{s}$ and $Z_u^{d}$ denote the sparse and dense output contributions of unit $u$, respectively, and define
$\Delta Z_u^{c}=Z_u^{d}-Z_u^{s}$. The sublayer output is
{
\small
\begin{equation}
    Y(\mathbf{a},\mathbf{b})
    =
    Y^{s}
    +
    \sum_{u\in\mathcal{U}}
    \left[
        (a_u-1)Z_u^{s}
        +
        b_u\Delta Z_u^{c}
    \right], \quad
    Y^{s}=\sum_{u\in\mathcal{U}}Z_u^{s}.
\end{equation}
}
Accordingly,
\begin{equation}
    \frac{\partial Y}{\partial a_u}=Z_u^{s},
    \qquad
    \frac{\partial Y}{\partial b_u}=\Delta Z_u^{c}.
\end{equation}
Let $G=\partial\mathcal{L}/\partial Y^{s}$. By the chain rule,
\begin{equation}
    \frac{\partial\mathcal{L}}{\partial a_u}
    =
    \left\langle G,Z_u^{s}\right\rangle,
    \qquad
    \frac{\partial\mathcal{L}}{\partial b_u}
    =
    \left\langle G,\Delta Z_u^{c}\right\rangle.
\end{equation}
The two gradients characterize the loss sensitivity to removing the base sparse plane and to adding complementary capacity conditioned on the base plane, respectively.

\subsubsection{Base and Conditional Importance.}

Averaging signed structural gradients may cause cancellation across
samples and tokens. We therefore use their second moments to define
the base-plane importance and complementary-plane conditional
importance:
\begin{equation}
\begin{aligned}
    I_u^{s}
    &=
    \mathbb{E}_{(x,t)\sim\mathcal{D}}
    \left[
        \left\langle G_{x,t},Z^{s}_{u,x,t}\right\rangle^{2}
    \right], \\
    I_u^{c}
    &=
    \mathbb{E}_{(x,t)\sim\mathcal{D}}
    \left[
        \left\langle
            G_{x,t},\Delta Z^{c}_{u,x,t}
        \right\rangle^{2}
    \right].
\end{aligned}
\end{equation}
Equivalently, these scores are the empirical Fisher diagonal terms
associated with the structural variables:
\begin{equation}
    I_u^{s}
    =
    \mathbb{E}
    \left[
        \left(
            \frac{\partial\mathcal{L}}{\partial a_u}
        \right)^2
    \right],
    \qquad
    I_u^{c}
    =
    \mathbb{E}
    \left[
        \left(
            \frac{\partial\mathcal{L}}{\partial b_u}
        \right)^2
    \right].
\end{equation}

Here, $I_u^{s}$ measures the sensitivity of the base sparse plane,
whereas $I_u^{c}$ measures the conditional importance of
allocating its complementary capacity. Because all units are evaluated
on the same reference model and calibration data, their scores are
globally comparable without additional training.

\subsection{Global $N\!:\!M$ Sparse-Capacity Allocation}

Given the base and complementary importance scores
$I_u^{s}$ and $I_u^{c}$, FlexNM jointly allocates sparse capacity
across functional units. The structural variables satisfy
\begin{equation}
    a_u,b_u\in\{0,1\},
    \qquad
    b_u\leq a_u,
\end{equation}
where the dependency constraint allows the complementary plane to be
selected only when the corresponding base plane is retained.

Let $C_u^{s}$ and $C_u^{c}$ denote the resource costs of the two
planes. Under a global budget $B$, FlexNM solves
\begin{equation}
\begin{aligned}
    \max_{\mathbf{a},\mathbf{b}}
    \quad &
    \sum_{u\in\mathcal{U}}
    \left(
        a_u I_u^{s}+b_u I_u^{c}
    \right) \\
    \mathrm{s.t.}
    \quad &
    \sum_{u\in\mathcal{U}}
    \left(
        a_u C_u^{s}+b_u C_u^{c}
    \right)
    \leq B,
    \qquad
    b_u\leq a_u,\ \forall u\in\mathcal{U}.
\end{aligned}
\end{equation}

FlexNM optimizes the allocation of the base and complementary sparse planes according to their estimated importance. Since attention heads and MLP units differ in computational structure and execution characteristics, their sparse capacities are allocated separately. Given a target sparsity ratio, each module type is assigned an independent budget and globally optimized across layers using dynamic programming, without prescribing layer-wise sparsity ratios. Consequently, the allocation is non-uniform across layers while maintaining the specified sparsity target for both module types.

\subsection{Integration with Base $N\!:\!M$ Pruners}
\label{sec:integration}

\subsubsection{Base-Pruner Integration.}

FlexNM and the base pruner address global capacity allocation and local weight optimization, respectively. The base pruner first generates an initial $N\!:\!M$ mask, from which FlexNM constructs complementary sparse planes using the original dense weights, estimates their importance, and determines the global capacity configuration. Given the optimized allocation $(\mathbf{a}^{*},\mathbf{b}^{*})$, the base pruner re-executes its original mask selection, reconstruction, or error-compensation procedure:
\begin{equation}
    \widehat{\Theta}
    =
    \mathcal{P}
    \left(
        \Theta,\mathcal{D},
        \mathbf{a}^{*},\mathbf{b}^{*}
    \right).
\end{equation}
Thus, FlexNM modifies only the capacity assigned to each functional unit, while leaving the local optimization mechanism of the base pruner unchanged.

\subsubsection{Activation-Aware Intra-Layer Refinement.}

During the layer-wise pruning pass, updates to preceding layers may alter subsequent activations and slightly shift the unit ranking from global estimation. FlexNM therefore refines each layer using updated calibration activations by directly measuring the change in activation reconstruction error caused by removing a base sparse plane or adding its complementary plane. This refinement preserves the globally assigned layer capacity and requires neither additional training nor backpropagation. Further details are provided in Appendix B of the supplementary material.

\begin{table*}[!t]
\centering
\small
\setlength{\tabcolsep}{2mm}
\renewcommand{\arraystretch}{0.85}
\begin{tabular}{c|c|c|ccccccc|c}
\toprule
\textbf{Model} & \textbf{Method} & \textbf{PPL}$\downarrow$ & \textbf{WG}$\uparrow $ & \textbf{PIQA}$\uparrow $ & \textbf{OBQA}$\uparrow $ & \textbf{HS}$\uparrow $ & \textbf{BQ}$\uparrow $ & \textbf{ARC\_E}$\uparrow $ &  \textbf{ARC\_C}$\uparrow $ & \textbf{Avg}$\uparrow $ \\
\midrule
\multirow{5}{*}{LLaMA-2-7B} & Dense &  7.26 & 68.98 & 79.05 & 44.20 & 76.02 & 77.74 & 74.58 & 46.25 & 66.69 \\
\cmidrule(lr){2-11}
 & Wanda & 15.43 & 61.33 & 70.84 & \textbf{37.00} & 55.20 & 67.55 & 57.83 & 31.74 & 54.50 \\
 & \cellcolor{gray!20}+FlexNM & \cellcolor{gray!20}12.51 & \cellcolor{gray!20}65.04 & \cellcolor{gray!20}72.42 & \cellcolor{gray!20}35.60 & \cellcolor{gray!20}62.26 & \cellcolor{gray!20}\textbf{73.85} & \cellcolor{gray!20}59.47 & \cellcolor{gray!20}\textbf{36.18} & \cellcolor{gray!20}57.83(+3.33) \\
 & SparseGPT & 13.38 & 66.14 & 72.69 & 36.60 & 59.31 & 70.09 & 60.06 & 34.64 & 57.08 \\
 & \cellcolor{gray!20}+FlexNM & \cellcolor{gray!20}\textbf{11.71} & \cellcolor{gray!20}\textbf{68.27} & \cellcolor{gray!20}\textbf{73.45} & \cellcolor{gray!20}36.80 & \cellcolor{gray!20}\textbf{62.97} & \cellcolor{gray!20}71.10 & \cellcolor{gray!20}\textbf{60.31} & \cellcolor{gray!20}34.04 & \cellcolor{gray!20}\textbf{58.13(+1.05)} \\
 
\midrule
\multirow{5}{*}{LLaMA-2-13B} & Dense & 6.73 & 72.30 & 80.52 & 45.20 & 79.38 & 80.58 & 77.53 & 49.23 & 69.25 \\
\cmidrule(lr){2-11}
 & Wanda & 12.24 & 67.25 & 75.52 & 36.20 & 63.13 & 75.60 & 63.51 & 37.12 & 59.76 \\
 & \cellcolor{gray!20}+FlexNM & \cellcolor{gray!20}\textbf{9.94} & \cellcolor{gray!20}70.80 & \cellcolor{gray!20}\textbf{76.12} & \cellcolor{gray!20}39.00 & \cellcolor{gray!20}\textbf{70.13} & \cellcolor{gray!20}\textbf{79.76} & \cellcolor{gray!20}\textbf{68.10} & \cellcolor{gray!20}\textbf{40.78} & \cellcolor{gray!20}\textbf{63.53(+3.77)} \\
 & SparseGPT & 11.26 & 69.85 & 75.35 & \textbf{39.80} & 65.59 & 78.62 & 65.24 & 39.33 & 61.97 \\
 & \cellcolor{gray!20}+FlexNM & \cellcolor{gray!20}9.98 & \cellcolor{gray!20}\textbf{72.53} & \cellcolor{gray!20}76.06 & \cellcolor{gray!20}39.40 & \cellcolor{gray!20}69.61 & \cellcolor{gray!20}78.78 & \cellcolor{gray!20}67.38 & \cellcolor{gray!20}40.02 & \cellcolor{gray!20}63.40(+1.43) \\

\midrule
\multirow{5}{*}{LLaMA-2-70B} & Dense & 5.71 & 77.98 & 82.75 & 48.80 & 83.81 & 83.70 & 80.98 & 57.25 & 73.61 \\
\cmidrule(lr){2-11}
& Wanda & 8.03 & 76.01 & 79.71 & 43.00 & 76.14 & 79.79 & 75.80 & 50.26 & 68.67 \\
 & \cellcolor{gray!20}+FlexNM & \cellcolor{gray!20}\textbf{7.92} & \cellcolor{gray!20}76.40 & \cellcolor{gray!20}\textbf{80.30} & \cellcolor{gray!20}\textbf{45.00} & \cellcolor{gray!20}\textbf{78.17} & \cellcolor{gray!20}\textbf{80.67} & \cellcolor{gray!20}77.06 & \cellcolor{gray!20}\textbf{51.28} & \cellcolor{gray!20}\textbf{69.84(+1.17)} \\
 & SparseGPT & 8.08 & 75.14 & 77.97 & 43.20 & 75.67 & 79.97 & 76.81 & 50.85 & 68.52 \\
 & \cellcolor{gray!20}+FlexNM & \cellcolor{gray!20}8.01 & \cellcolor{gray!20}\textbf{77.11} & \cellcolor{gray!20}79.22 & \cellcolor{gray!20}44.40 & \cellcolor{gray!20}76.74 & \cellcolor{gray!20}78.23 & \cellcolor{gray!20}\textbf{77.99} & \cellcolor{gray!20}51.19 & \cellcolor{gray!20}69.27(+0.75) \\

\midrule
\multirow{5}{*}{LLaMA-3-8B} & Dense & 9.44 & 72.77 & 80.74 & 45.00 & 79.13 & 81.50 & 77.74 & 53.58 & 70.07 \\
\cmidrule(lr){2-11}
 & Wanda & 35.68 & 60.22 & 67.68 & 31.60 & 47.80 & 66.02 & 51.35 & 29.69 & 50.62 \\
 & \cellcolor{gray!20}+FlexNM & \cellcolor{gray!20}23.85 & \cellcolor{gray!20}66.22 & \cellcolor{gray!20}69.97 & \cellcolor{gray!20}31.40 & \cellcolor{gray!20}53.62 & \cellcolor{gray!20}72.45 & \cellcolor{gray!20}51.89 & \cellcolor{gray!20}31.48 & \cellcolor{gray!20}53.86(+3.24) \\
 & SparseGPT & 22.88 & 66.30 & 71.11 & 33.20 & 58.00 & \textbf{74.50} & \textbf{57.37} & 33.62 & 56.30 \\
 & \cellcolor{gray!20}+FlexNM & \cellcolor{gray!20}\textbf{19.18} & \cellcolor{gray!20}\textbf{68.03}& \cellcolor{gray!20}\textbf{71.22} & \cellcolor{gray!20}\textbf{35.20} & \cellcolor{gray!20}\textbf{58.77} & \cellcolor{gray!20}72.87 & \cellcolor{gray!20}55.39 & \cellcolor{gray!20}\textbf{35.07} & \cellcolor{gray!20}\textbf{56.65(+0.35)} \\

\midrule
\multirow{5}{*}{Qwen3-32B} & Dense &  12.23 & 73.09 & 82.10 & 46.60 & 82.62 & 86.61 & 83.21 & 60.75 & 73.57 \\
\cmidrule(lr){2-11}
& Wanda & 16.26 & 69.69 & 78.02 & 42.40 & 73.57 & 87.68 & 79.04 & 54.86 & 69.32 \\
& \cellcolor{gray!20}+FlexNM & \cellcolor{gray!20}14.05 & \cellcolor{gray!20}70.56 & \cellcolor{gray!20}\textbf{79.27} & \cellcolor{gray!20}42.00 & \cellcolor{gray!20}75.12 & \cellcolor{gray!20}87.80 & \cellcolor{gray!20}77.53 & \cellcolor{gray!20}55.46 & \cellcolor{gray!20}69.68(+0.36) \\
 & SparseGPT & 15.70 & \textbf{71.82} & 78.35 & \textbf{43.00} & 74.31 & 88.04 & 78.91 & 55.63 & 70.01 \\
 
 & \cellcolor{gray!20}+FlexNM & \cellcolor{gray!20}\textbf{13.74} & \cellcolor{gray!20}70.48 & \cellcolor{gray!20}78.56 & \cellcolor{gray!20}42.60 & \cellcolor{gray!20}\textbf{75.79} & \cellcolor{gray!20}\textbf{89.45} & \cellcolor{gray!20}\textbf{79.46} & \cellcolor{gray!20}\textbf{57.00} & \cellcolor{gray!20}\textbf{70.48(+0.47)} \\
 
\bottomrule
\end{tabular}
\caption{C4 perplexity$\downarrow$ and zero-shot accuracy (\%)$\uparrow$
across seven benchmark tasks for different models and base pruners,
with and without FlexNM, under $2\!:\!4$ sparsity. The best result among the sparse models for each metric is highlighted in bold.}
\label{tab:performance}
\end{table*}

\section{Experiments}

\subsection{Experiment Setup}

\subsubsection{Models and Baselines.}
We evaluate FlexNM on transformer-based LLMs, including the LLaMA series (LLaMA-2-7B / 13B/70B and LLaMA-3-8B) \cite{touvron2023llama2,dubey2024llama3} and the Qwen3-32B   \cite{yang2025qwen3technicalreport}.
To evaluate the effectiveness of FlexNM in enhancing base pruners, we first apply it to two representative post-training pruning methods, Wanda \cite{Wanda2024a} and SparseGPT \cite{frantar2023SparseGPT}. We then assess its compatibility with DenoiseRotator \cite{gu2026denoiserotator}, which improves weight prunability through distribution transformation. Finally, to further demonstrate the effectiveness of FlexNM in adaptively allocating sparse planes, we compare it against Týr-the-Pruner \cite{li2026tyr}, a global structured pruning method, and SpenseGPT \cite{SpenseGPT}, an $N\!:\!M$--dense hybrid sparsity approach.

\subsubsection{Evaluation Setup.}
We use the llm-eval-harness  \cite{gao2021llm-eval} to evaluate all methods on seven zero-shot tasks: ARC-c, ARC-e  \cite{clark2018data-arc_e_c}, WinoGrande (WG)  \cite{sakaguchi2020data-winogrande}, BoolQ (BQ) \cite{clark2019boolq}, HellaSwag (HS) \cite{zellers2019data-hellaswag}, OpenBookQA (OBQA) \cite{openbookqa-2018-suit}, and PIQA  \cite{bisk2020data-piqa}.

\subsubsection{Implementation Details.}
We calibrate using 128 C4 samples (sequence length: 2048). All experiments are conducted with PyTorch and Hugging Face Transformers on a single NVIDIA A800 GPU, except for the 70B model which uses two GPUs. We additionally evaluate on the WikiText2 \cite{merity2017wikitext2} dataset to further validate our approach.

\subsection{Main Results}
\subsubsection{Boosting Base Pruners.}

Table~\ref{tab:performance} reports the results of integrating FlexNM
with Wanda and SparseGPT. Across five model variants and both base pruners, FlexNM consistently reduces C4 perplexity and improves average zero-shot accuracy, with an average PPL reduction of approximately $2.81$ and an average zero-shot accuracy gain of $1.59$ percentage points. These results demonstrate the general applicability of FlexNM for improving different base pruners.

The gains are generally larger with Wanda, averaging a PPL reduction of $3.87$ and a zero-shot accuracy improvement of $2.37$ percentage points, compared with $1.74$ and $0.81$ for SparseGPT. Wanda relies primarily on local importance scores without explicit weight reconstruction, leaving greater room for improvement through global capacity allocation. In contrast, SparseGPT already mitigates local reconstruction errors using second-order information and weight compensation. Moreover, FlexNM focuses on the global importance of sparse planes without explicitly modeling intra-layer reconstruction redundancy, so its objective is not fully aligned with SparseGPT's local compensation mechanism. This limitation partly explains the smaller gains over SparseGPT. Nevertheless, the consistent improvements show that local reconstruction alone cannot fully resolve module-type-wise capacity mismatches and further confirm the complementarity between global capacity allocation and local error compensation. Additional analyses and limitations are discussed in Appendix C.

\begin{table}[t]
\centering
\small
\setlength{\tabcolsep}{2mm}
\renewcommand{\arraystretch}{0.85}
\begin{tabular}{c|c|c|c}
\toprule
\textbf{Model} & \textbf{Method} & \textbf{PPL}$\downarrow$ & \textbf{Avg}$\uparrow$ \\
\midrule
\multirow{7}{*}{LLaMA-2-7B} & Dense & 7.26 & 66.69 \\
\cmidrule(lr){2-4}
 & Wanda & 15.43 & 54.50 \\
 & + DR & 13.71 & 57.44(+2.94)\\
 & \cellcolor{gray!20}+DR+FlexNM & \cellcolor{gray!20}\textbf{11.02} & \cellcolor{gray!20}\textbf{59.72(+5.22)} \\
 \cmidrule(lr){2-4}
 & SparseGPT & 13.38 & 57.08 \\
 & +DR & 11.71 & 57.99(+0.91) \\
 & \cellcolor{gray!20}+DR+FlexNM & \cellcolor{gray!20}\textbf{10.62} & \cellcolor{gray!20}\textbf{59.16(+2.08)} \\
\midrule
\multirow{7}{*}{LLaMA-2-13B} & Dense & 6.73 & 69.25 \\
\cmidrule(lr){2-4}
 & Wanda & 12.24 & 59.76 \\
 & +DR & 12.21 & 59.40(-0.36) \\
 & \cellcolor{gray!20}+DR+FlexNM & \cellcolor{gray!20}\textbf{9.53} & \cellcolor{gray!20}\textbf{63.94(+4.18)} \\
 \cmidrule(lr){2-4}
 & SparseGPT & 11.26 & 61.97 \\
 & +DR & 9.65 & 63.71(+1.74) \\
 & \cellcolor{gray!20}+DR+FlexNM & \cellcolor{gray!20}\textbf{9.45} & \cellcolor{gray!20}\textbf{64.28(+2.31)} \\
\bottomrule
\end{tabular}
\caption{Perplexity$\downarrow$  on C4 and zero-shot accuracy (\%) $\uparrow$  using DenoiseRotator (DR) with FlexNM under $2\!:\!4$ sparsity.}

\label{tab:denoise}
\end{table}

\subsubsection{Combining with Distribution Transformation.}
Table~\ref{tab:denoise} evaluates the integration of FlexNM with DenoiseRotator (DR). To isolate distribution transformation from sparse allocation, we first apply the complete DR transformation and then use the transformed model as the baseline for subsequent pruning. Across both model scales and base pruners, adding FlexNM consistently improves the DR results, yielding an average additional PPL reduction of approximately $1.67$ and an average zero-shot accuracy gain of $2.14$ percentage points. 
DR improves local weight distributions and mask quality, whereas FlexNM addresses module-type-wise capacity mismatches through global sparse-plane allocation. For Wanda on LLaMA-2-13B, DR alone provides little improvement, while adding FlexNM reduces PPL from $12.21$ to $9.53$ and increases zero-shot accuracy from $59.40\%$ to $63.94\%$, confirming their complementarity.

\begin{table}[t]
\centering
\small
\setlength{\tabcolsep}{2mm}
\renewcommand{\arraystretch}{0.85}
\begin{tabular}{c|c|c|c|c}
\toprule
\textbf{Sparsity} & \textbf{Structure} & \textbf{Method} & \textbf{PPL}$\downarrow$ & \textbf{Avg}$\uparrow$ \\
\midrule
Dense & -- & -- & 6.73 & 69.25 \\
\midrule
\multirow{3}{*}{30\%} & Structured & Týr-the-Pruner & 9.89 & 62.72\\
 & Dense+$2\!:\!4$ & SpenseGPT & 8.57 & 62.31 \\
 & \cellcolor{gray!20}Adaptive $2\!:\!4$ & \cellcolor{gray!20}FlexNM & \cellcolor{gray!20}\textbf{8.29} & \cellcolor{gray!20}\textbf{66.60} \\
\midrule
\multirow{3}{*}{40\%} & Structured & Týr-the-Pruner & 11.79& 57.13\\
 & Dense+$2\!:\!4$ & SpenseGPT & 10.43 & 59.43 \\
 & \cellcolor{gray!20}Adaptive $2\!:\!4$ & \cellcolor{gray!20}FlexNM & \cellcolor{gray!20}\textbf{9.05} & \cellcolor{gray!20}\textbf{66.43} \\
\midrule
\multirow{2}{*}{60\%} & Structured & Týr-the-Pruner &27.60 & 49.11\\
 & \cellcolor{gray!20}Adaptive $2\!:\!4$ & \cellcolor{gray!20}FlexNM & \cellcolor{gray!20}\textbf{11.35}& \cellcolor{gray!20}\textbf{55.73}\\
\midrule
\multirow{2}{*}{70\%} & Structured & Týr-the-Pruner & 46.83& 41.08\\
 & \cellcolor{gray!20}Adaptive $2\!:\!4$ & \cellcolor{gray!20}FlexNM &\cellcolor{gray!20}\textbf{23.65} & \cellcolor{gray!20}\textbf{45.70}\\

\bottomrule
\end{tabular}
\caption{Comparison of C4 perplexity$\downarrow$ and zero-shot accuracy (\%)$\uparrow$ across sparsity levels and structures on LLaMA-2-13B. FlexNM and SpenseGPT use Wanda pruning.}
\label{tab:sparsity}
\end{table}

\subsubsection{Comparison of Sparse-Plane Allocation Strategies.}
Table \ref{tab:sparsity} evaluates the effectiveness of FlexNM in unifying structured capacity allocation with $N\!:\!M$ sparsity. FlexNM performs global allocation over complete $N\!:\!M$ sparse planes, enabling arbitrary model-level sparsity while preserving a regular local $N\!:\!M$ pattern. Compared with SpenseGPT \cite{SpenseGPT}, whose dense–$2\!:\!4$ hybrid design is restricted to sparsity levels below 50\%, FlexNM supports a broader sparsity range and achieves better performance even at 30\% and 40\% sparsity. This indicates that importance-aware allocation of sparse planes is more effective than directly mixing dense and $2\!:\!4$ structures.

We further compare FlexNM with Týr-the-Pruner \cite{li2026tyr}, which supports arbitrary sparsity through structured pruning. FlexNM consistently achieves substantially lower perplexity and higher zero-shot accuracy, with the advantage becoming more pronounced at high sparsity levels. These results validate the central design of FlexNM: by performing structured global allocation over fine-grained $N\!:\!M$ sparse planes, it combines flexible model-level sparsity control with fine-grained weight preservation within a unified framework.

\begin{table}[t]
\centering
\small
\setlength{\tabcolsep}{2mm}
\renewcommand{\arraystretch}{0.85}
\begin{tabular}{c|cc|cc}
\toprule
 \multirow{2}{*}{\textbf{Setting}} & \multicolumn{2}{c}{\textbf{Wanda}} & \multicolumn{2}{|c}{\textbf{SparseGPT}} \\
\cmidrule(lr){2-5}
   & \textbf{PPL}$\downarrow$ & \textbf{Avg}$\uparrow$ & \textbf{PPL}$\downarrow$ & \textbf{Avg}$\uparrow$ \\
  \midrule
 Vanilla & 12.24 & 59.76 & 11.26 & 61.97 \\
 +FlexNM & \textbf{9.94} &\textbf{ 63.53} & \textbf{9.98 }& \textbf{63.40} \\
 +FlexNM(Attn) & 10.49 & 63.23 & 10.10 & 63.10 \\
 +FlexNM(MLP) & 11.57 & 58.85 & 11.13 & 61.06 \\
 +FlexNM(w/o Refinement) & 10.38 & 63.26 & 10.08 & 62.80 \\
\bottomrule
\end{tabular}
\caption{Ablation results for module-wise non-uniform allocation and intra-layer refinement on LLaMA-2-13B.}
\label{tab:module_Ablation}
\end{table}

\begin{figure}[t]
    \centering

    \begin{minipage}[t]{0.98\linewidth}
    \centering
    \includegraphics[width=0.98\linewidth]{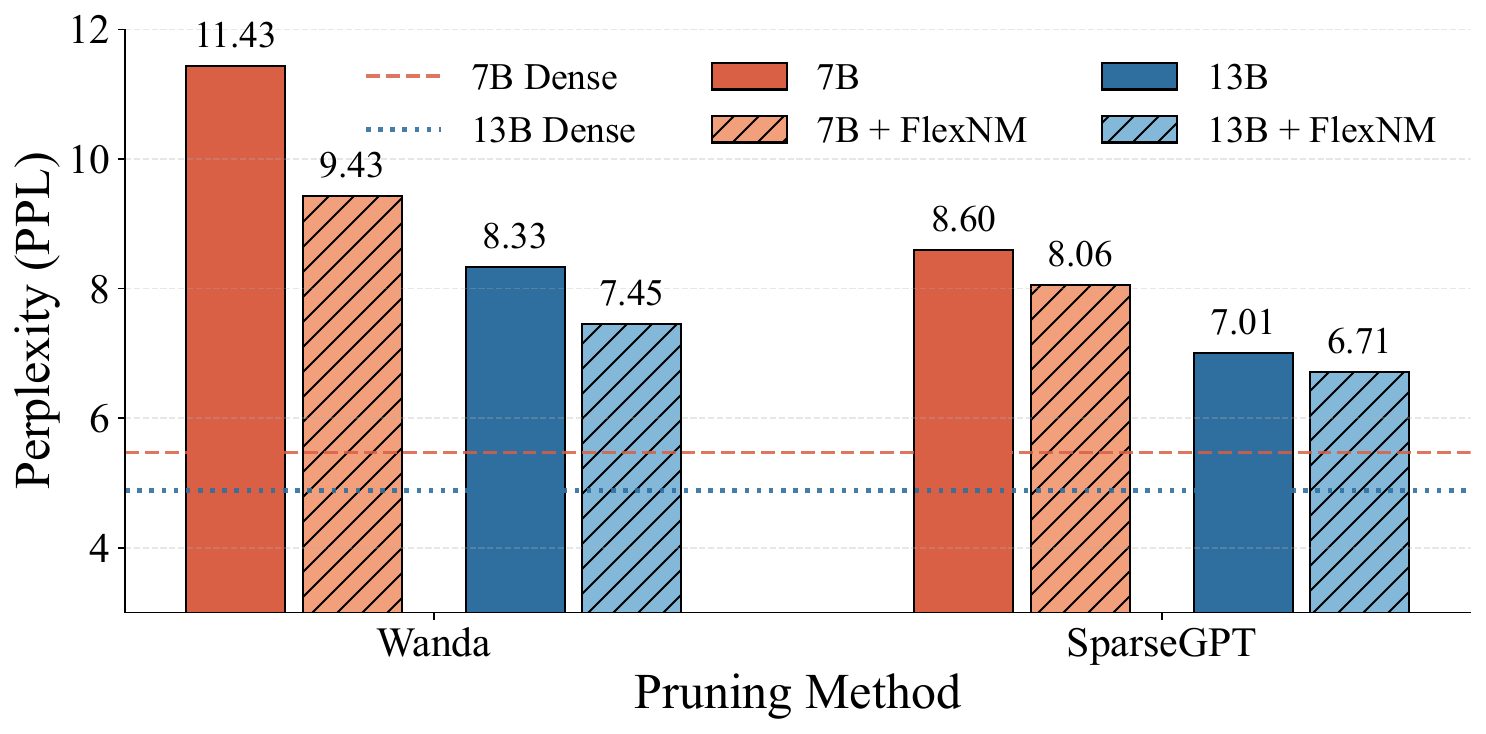} % Reduce the figure size so that it is slightly narrower than the column. Don't use precise values for figure width.This setup will avoid overfull boxes.
    \subcaption{}
    \end{minipage}

    \hfill
    \begin{minipage}[t]{0.98\linewidth}
    \centering
    \includegraphics[width=0.98\linewidth]{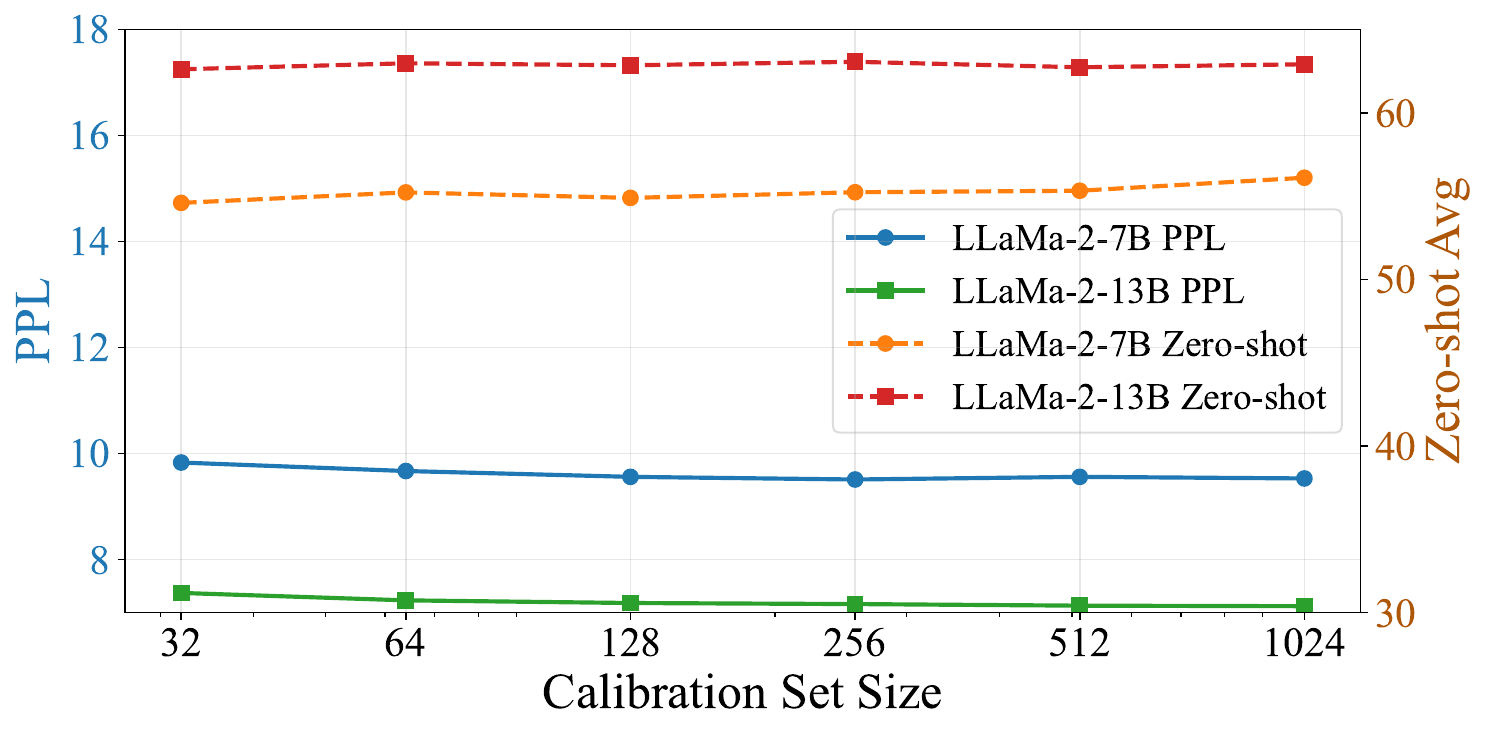} % Reduce the figure size so that it is slightly narrower than the column. Don't use precise values for figure width.This setup will avoid overfull boxes.
    \subcaption{}
    \end{minipage}
    
    \caption{
    (a) PPL$\downarrow$ of WikiText2 on LLaMA-2-7B and LLaMA-2-13B with $2\!:\!4$ sparsity; (b) the impact of the size of calibration data on PPL$\downarrow$ of WikiText2 and zero-shot accuracy$\uparrow$ on LLaMA-2-7B and LLaMA-2-13B with $2\!:\!4$ sparsity.
    }
    \label{fig_data_num}
    
\end{figure}

\begin{figure*}[tb]
    \centering
    % =========================
    % Left: Figure (a)
    % =========================
    \begin{minipage}[t]{0.33\textwidth}    
        \centering
        \includegraphics[width=\linewidth]{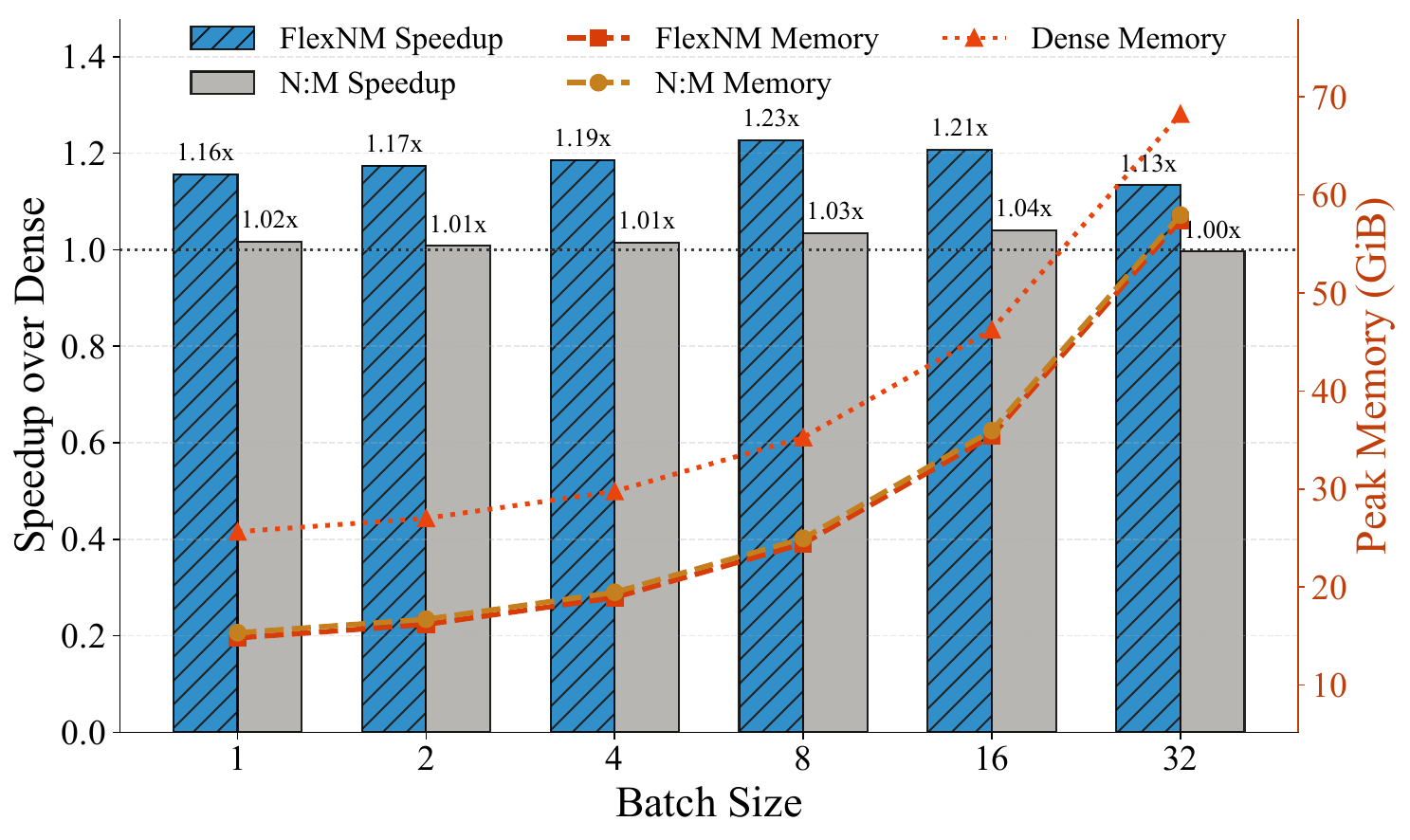}
        \subcaption{Prefill efficiency under $2\!:\!4$ sparsity}
    \end{minipage}%
    \hfill
    % =========================
    % Middle: Figure (b)
    % =========================
    \begin{minipage}[t]{0.33\textwidth}    
        \centering
        \includegraphics[width=\linewidth]{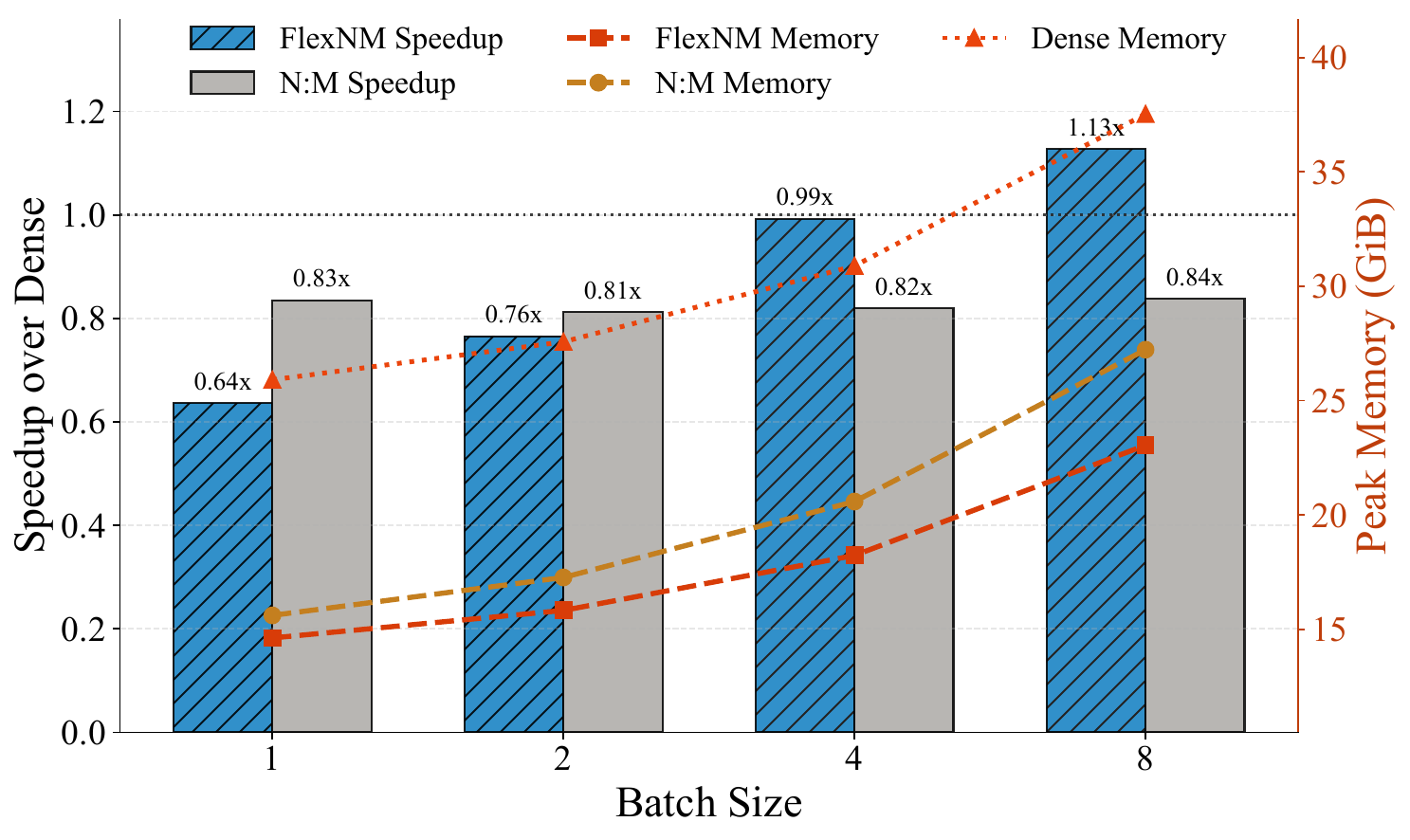}
        \subcaption{Decode efficiency under $2\!:\!4$ sparsity}
    \end{minipage}%
    \hfill
    % =========================
    % Right: Figure (c)
    % =========================
    \begin{minipage}[t]{0.33\textwidth}    
        \centering
        \includegraphics[width=\linewidth]{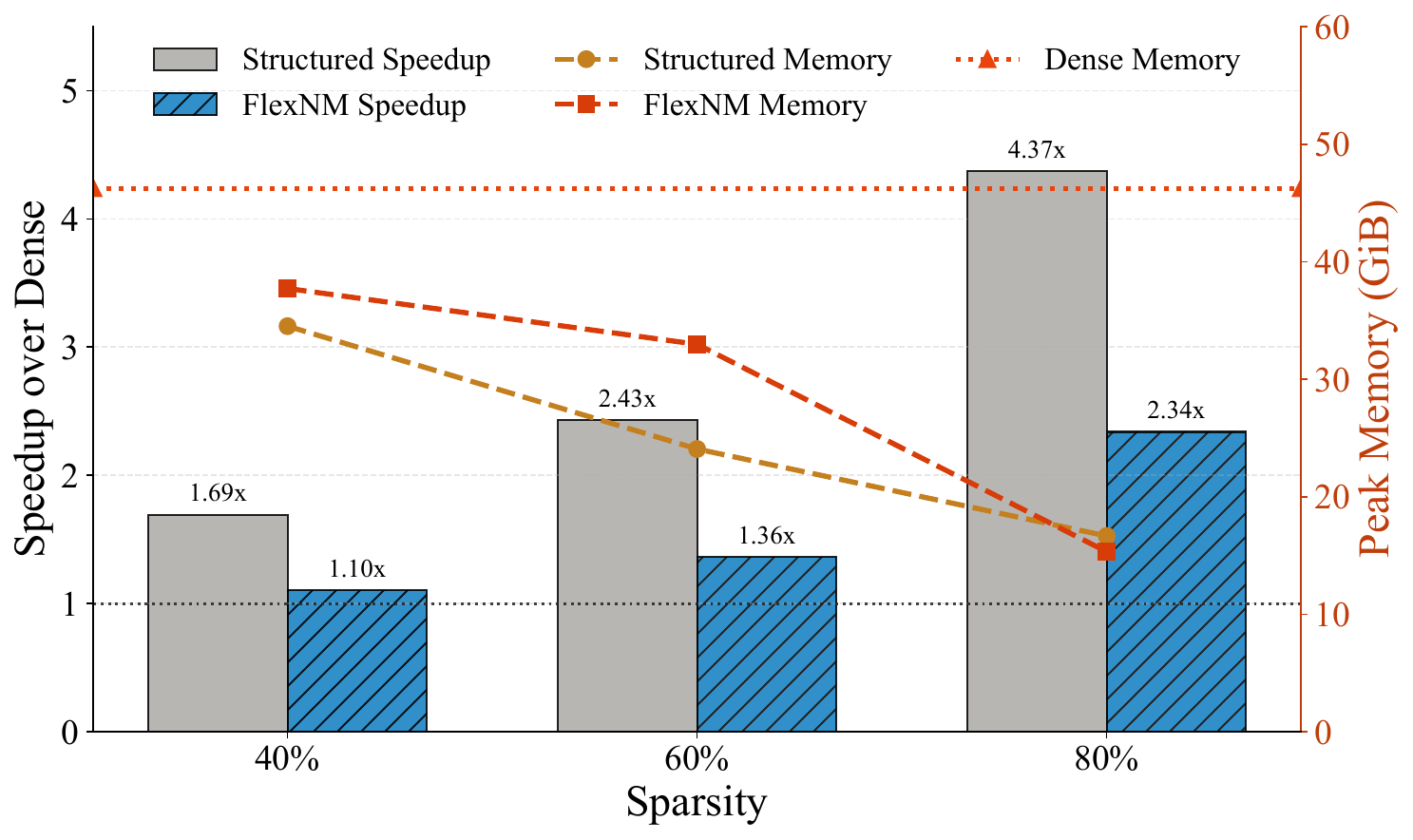}
        \subcaption{Comparison with structured pruning}
    \end{minipage}
   
    \caption{
    End-to-end inference efficiency of FlexNM on LLaMA-2-13B using a single NVIDIA A800 GPU: (a) prefill speedup and peak memory across batch sizes under $2\!:\!4$ sparsity; (b) decode speedup and peak memory across batch sizes under $2\!:\!4$ sparsity; and (c) comparison with structured pruning across sparsity levels at batch size 16. The sequence length is 2048 in all experiments.
    }
    \label{fig_efficiency}
    
\end{figure*}

\subsection{Ablation Study}

\subsubsection{Impact of Module-wise Allocation and Intra-Layer Refinement.}
Table \ref{tab:module_Ablation} reports the module ablation results on LLaMA-2-13B. Applying non-uniform allocation only to attention substantially reduces PPL and improves zero-shot accuracy, indicating that preserving critical information-routing paths is particularly important for downstream performance. In contrast, MLP-only allocation slightly improves PPL but decreases zero-shot accuracy, suggesting that better average token prediction does not necessarily preserve task-discriminative features. Nevertheless, jointly optimizing attention and MLP consistently outperforms attention-only, showing that MLP allocation becomes beneficial when coordinated with reliable upstream information routing. Removing intra-layer refinement degrades both metrics under Wanda and SparseGPT, confirming its effectiveness in correcting estimation errors. However, its gains are relatively modest compared with the overall improvement over the vanilla baselines, indicating that most of FlexNM’s benefit originates from the proposed global capacity allocation, while intra-layer refinement provides an additional performance boost.

\subsubsection{Generalization to WikiText2 Calibration.}
While our main experiments use C4 for calibration, Figure~\ref{fig_data_num} (a) further evaluates FlexNM with WikiText2 to examine its robustness to a different calibration distribution. We combine FlexNM with both Wanda and SparseGPT and observe consistent perplexity reductions across the two model scales and base pruners. Together with the C4-based results, these findings show that the effectiveness of FlexNM is not tied to a specific calibration dataset or base pruning mechanism.

\subsubsection{Impact of Calibration Set Size.}
To further validate FlexNM beyond the C4 calibration setting used in our main experiments, Figure~\ref{fig_data_num} (b) studies its sensitivity to the number of WikiText2 calibration samples, using Wanda as the base pruner. Increasing the calibration-set size from 32 to 1024 gradually reduces perplexity on both LLaMA-2-7B and LLaMA-2-13B, while zero-shot accuracy remains stable or improves slightly. Most of the gains are achieved with 128--256 samples, after which the performance curves largely plateau. Notably, FlexNM remains competitive with only 32 samples, indicating that reliable global sparse-plane importance estimates can be obtained from a relatively small calibration set.

\subsection{Efficiency Analysis}

\subsubsection{Compression Overhead.}

FlexNM leaves the base pruner's local optimization unchanged. The compression pipeline uses two base-pruner passes: the first generates initial $N!:!M$ masks, and the second produces the final model under FlexNM's allocated capacity. Between them, FlexNM computes structural-gradient importance scores on calibration data and performs global sparse-capacity allocation. We report only the overhead of this allocation stage, excluding both pruning passes. It takes approximately $4$, $6$, and $30$ minutes for LLaMA-2-7B, LLaMA-2-13B, and LLaMA-2-70B, respectively. This one-time post-training cost does not affect inference. Detailed compression times are reported in Appendix D.

\subsubsection{Inference Speedup and Memory Efficiency.}

FlexNM preserves regular execution by assigning each functional unit one of three configurations: retaining both complementary sparse planes recovers a dense operator, retaining only the base plane yields an $N\!:\!M$ operator, and retaining neither plane removes the unit. Before inference, MLP channels and attention heads with the same configuration are reordered and grouped, allowing dense and $2\!:\!4$ operations to be executed in compact blocks while fully removed units are skipped.
Figure~\ref{fig_efficiency} reports the end-to-end speedup and peak memory of LLaMA-2-13B with a sequence length of 2048 on a single NVIDIA A800 GPU, using PyTorch's \texttt{to\_sparse\_semi\_structured} function. During prefill, FlexNM achieves $1.13\times$--$1.23\times$ speedup, outperforming the $1.00\times$--$1.04\times$ of uniform $2\!:\!4$ sparsity with comparable memory usage. During decoding, it provides greater speedups at moderate and large batch sizes while substantially reducing memory through functional-unit removal. At small batch sizes, kernel-launch overhead limits acceleration.

Figure~\ref{fig_efficiency} (c) further compares FlexNM with global structured pruning (Týr-the-Pruner) at batch size 16. As sparsity increases from $40\%$ to $80\%$, the speedup of FlexNM rises from $1.10\times$ to $2.34\times$, showing that its execution efficiency scales with sparsity. Although it remains slower than fully structured pruning, FlexNM preserves finer-grained $N\!:\!M$ weight selection. These results indicate that sparse-plane allocation improves both compression quality and inference efficiency over uniform $N\!:\!M$ sparsity.

\section{Conclusion}
In this work, we presented FlexNM, a training-free framework that reformulates conventional $N\!:\!M$ pruning from local weight selection into global sparse-capacity allocation. By decomposing each functional unit into two complementary $N\!:\!M$ sparse planes, FlexNM jointly evaluates the weights retained and pruned by an initial local mask and allocates capacity across MLP units and attention heads according to their importance. FlexNM modifies only the global capacity configuration, while preserving the local mask-selection, reconstruction, and error-compensation mechanisms of the base pruner. Experiments across multiple model families and pruning methods demonstrate consistent improvements in the accuracy--sparsity trade-off, as well as complementarity with distribution-transformation techniques. These results highlight the importance of exploiting module-type-wise structural heterogeneity and suggest that global capacity allocation provides an effective direction for improving the flexibility and performance of hardware-friendly $N\!:\!M$ sparsity.

\bibliography{aaai2027}


\end{document}